\documentclass[10pt,letterpaper]{article}
\usepackage[letterpaper,textwidth=6.15in,textheight=9.2in,top=0.85in,headheight=14pt,headsep=17pt,footskip=28pt]{geometry}
\usepackage{times}
\usepackage[T1]{fontenc}
\usepackage{amsmath,booktabs,graphicx,xcolor}
\definecolor{ink}{HTML}{172B3A}
\definecolor{accent}{HTML}{006960}
\definecolor{slate}{HTML}{405965}
\usepackage[colorlinks=true,linkcolor=accent,citecolor=accent,urlcolor=accent]{hyperref}
\hypersetup{pdftitle={SpanBench: When Does Bidirectional Generation Help? Masked Diffusion for Multi-Span Infilling and Local Editing},pdfauthor={Ashraf Shaik}}
\renewcommand{\arraystretch}{1.16}
\makeatletter
\renewcommand{\section}{\@startsection{section}{1}{0pt}{-8pt plus -1pt minus -1pt}{4pt}{\normalfont\fontsize{12}{14}\selectfont\bfseries\color{ink}}}
\renewcommand{\subsection}{\@startsection{subsection}{2}{0pt}{-4pt plus -1pt minus -.5pt}{-.55em}{\normalfont\fontsize{10}{11}\selectfont\bfseries\color{ink}}}
\newcommand{\subhead}[1]{\subsection{#1.}}
\renewcommand{\@makecaption}[2]{\vskip 4pt{\small\color{slate}\textbf{#1.} #2\par}\vskip 1pt}
\def\ps@span{\def\@oddhead{\vbox{\hbox to\textwidth{\color{slate}\small\textbf{SpanBench}\hfil\itshape Masked diffusion for infilling and local editing}\vskip3pt\hrule height .35pt}}\let\@evenhead\@oddhead\def\@oddfoot{\hfil\small\color{slate}\thepage\hfil}\let\@evenfoot\@oddfoot}
\def\ps@opening{%
  \let\@oddhead\@empty\let\@evenhead\@empty
  \def\@oddfoot{\normalfont\footnotesize
    \href{https://openreview.net/forum?id=tTHr8fPbXm}{DiffuLM Workshop},
    40th Conference on Neural Information Processing Systems (NeurIPS 2026).\hfil\thepage}%
  \let\@evenfoot\@oddfoot}
\makeatother
\newcommand{\lead}[1]{\noindent\textbf{#1.}\enspace}
\newcommand{\note}[1]{{\noindent\small\color{slate}#1\par}}
\newenvironment{displaytable}{\par\addvspace{4pt}\noindent\begin{minipage}{\linewidth}\centering}{\end{minipage}\par\addvspace{4pt}}
\newcommand{\art}[1]{\href{https://arxiv.org/abs/#1}{arXiv:#1}}
\title{SpanBench: When Does Bidirectional Generation Help? Masked Diffusion for Multi-Span Infilling and Local Editing}
\author{Ashraf Shaik}
\date{}
\begin{document}
\thispagestyle{opening}
\begingroup
\setlength{\parskip}{0pt}
\begin{center}
{\fontsize{17.5}{21}\selectfont\bfseries\color{ink}
SpanBench: When Does Bidirectional Generation Help?\par}
\vspace{5pt}
{\fontsize{12.2}{15}\selectfont\color{ink}
Masked Diffusion for Multi-Span Infilling and Local Editing\par}
\vspace{12pt}
{\large\bfseries Ashraf Shaik}\\[2pt]
CoreWeave\\[1pt]
\href{mailto:ashaik@coreweave.com}{\texttt{ashaik@coreweave.com}}\\[5pt]
\large\href{https://moonshot-s.github.io/spanbench/}{\textbf{Website}}%
\enspace$\cdot$\enspace
\href{https://github.com/moonshot-s/spanbench}{\textbf{Code}}
\end{center}
\endgroup
\begin{list}{}{\setlength{\leftmargin}{34pt}\setlength{\rightmargin}{34pt}%
\setlength{\parsep}{0pt}\setlength{\listparindent}{0pt}\setlength{\topsep}{8pt}}
\item[]
\fontsize{10}{12}\selectfont
\begin{center}\large\textbf{Abstract}\end{center}
\vspace{3pt}
Masked diffusion lets Dream-Coder fill several gaps at once, but the editor
must choose their lengths in advance. We compare Dream-Coder with
Qwen2.5-Coder 7B, the autoregressive model used to initialize it.
SpanBench is a diagnostic suite for Python programs and English Wikipedia
passages. Most tasks test whether a model can repeat a usable name.
We removed one identifier from eight places in each of 29 development
programs. Any consistent replacement that passed the tests counted.
We gave Dream-Coder one mask token per gap regardless of the original
name's length. It solved all 29 on the first try. Qwen solved 22 when asked
for all eight names together with a one-token hint. With three masks per
gap for Dream-Coder and a three-token hint for Qwen, both solved 21.
Qwen could use more or fewer tokens than suggested. When we copied
its first answer to every gap, 25 programs passed. The difference
between copying and asking for all eight names was inconclusive.
Neither model clearly led on held-out renames or edits to function
definitions and calls. Restricting renames to marked words preserved
the surrounding text by construction. When a coding assistant knows
which sites share a name, it can ask for the name once, reuse it at
those sites and run the tests.
\end{list}

\section{Introduction}
Editing a program often requires changing several parts of it together.
Renaming a parameter affects its definition, its uses and calls that pass
it by keyword. In \texttt{resize(photo, width=photo.width)}, only the first
\texttt{width} should become \texttt{target\_width}. The second is an
attribute of the photo.
A masked diffusion model like Dream-Coder~\cite{dreamcoder} can use a name
it chose near the end of a program to fill a gap near the start. An
autoregressive model writes from left to right, but the editor can still
show it all the gaps at once. If we only ask for one fill at a time, we may
mistake a limitation of the editor for a limitation of the model.

We mark the gaps in advance. In one program we removed a name
from its definition and seven uses. Given three tokens per gap, Dream-Coder
wrote \texttt{2D\_list} eight times. The names agreed, but Python names
cannot start with a digit. With one token per gap it wrote \texttt{triangle}
and the program passed its tests. Mask length mattered even with one gap.
Dream-Coder solved 21 of 35 such programs with three tokens and none with eight.

\noindent\textbf{Main findings.}\enspace
\textbf{(1)}~With one mask per gap, Dream-Coder solved all 29 eight-gap programs on the first try.
Qwen solved 22 when asked for all eight names together with a one-token hint.
\textbf{(2)}~At three tokens per gap, Qwen solved six with separate requests and 21 with a joint request, tying
Dream-Coder. Copying Qwen's first answer solved 25. The difference from a joint request was inconclusive.
\textbf{(3)}~On function signatures and calls, Qwen solved 46 of 89 cases with
fill-in-the-middle and Dream-Coder solved 42. The difference was inconclusive.
\textbf{(4)}~On held-out renames, Dream-Coder led Qwen patches by 5.9 percentage
points under the original rule (95\% interval $[-1.0,13.3]$). Exact scoring
put patches ahead of full rewrites for Qwen. Dream-Coder's logs ended
before its answer, so we could not score it exactly.
\section{Background and study design}
\label{design}
\subhead{Related work}
A diffusion model learns to undo changes made to its training examples.
For text, one way to do this is to replace some tokens with a mask symbol
and train the model to recover them. Austin et al.~\cite{d3pm} studied this
choice alongside other ways of corrupting discrete data. Sahoo et al.~\cite{mdlm}
showed how to express the training objective as a mixture of masked language
modeling losses. SEDD~\cite{sedd} takes a related approach by estimating the
ratios of probabilities of different sequences.

LLaDA~\cite{llada} trains a Transformer from scratch to predict masked tokens.
Dream 7B~\cite{dream} starts from an autoregressive model and learns to fill
gaps over successive rounds of prediction. Xie et al.~\cite{dreamcoder}
initialized Dream-Coder~7B from Qwen2.5-Coder~7B~\cite{qwen} and continued
training it with a diffusion objective. If two gaps depend on one another, the order in
which the model fills them may matter~\cite{parallel,trap}. A name that the
model has already written can guide a later prediction. Two names predicted
in the same step cannot guide each other in that step.

Autoregressive (AR) models can also read the text on both sides of a gap.
InCoder~\cite{incoder} and fill-in-the-middle training~\cite{fim} put the text
that follows the gap into the prompt before the model generates the missing
text. With Dream-Coder, we also have to decide in advance how many
tokens to mask.
Work on template infilling~\cite{template} studies how to specify the missing
text, and DreamOn~\cite{dreamon} lets the model change the length of a
completion. We test how sensitive Dream-Coder is to the length we choose.

Some editing tasks also require finding all the passages affected by a
factual change~\cite{ledger,editprop}. In our rename task we supply the
locations and the new name. This lets us check separately whether the model
wrote the name correctly and whether the editor left the rest of the article
alone.

\subhead{How we asked for the missing text}
Suppose we remove a parameter's name from a function definition and from
a line that uses it. We can ask for the two names together or fill the
first gap before asking about the second. We tested four ways to do this.

\begin{displaytable}
\small
\begin{tabular*}{.96\linewidth}{@{\extracolsep{\fill}}lp{.69\linewidth}@{}}
\toprule
Method & What the model sees and writes\\
\midrule
Masked diffusion & Dream-Coder sees both gaps as masked tokens in the same
program. It fills the masks over several steps.\\[3pt]
Fill-in-the-middle & Qwen sees the text before and after the first gap. We
leave the second gap blank. We insert the first answer before asking for
the second.\\[3pt]
Separate requests & Qwen sees numbered gaps. We ask for one answer at a time
and insert it before the next request.\\[3pt]
Joint request & Qwen sees the same numbered gaps and returns both answers in
one response. It writes that response from left to right.\\
\bottomrule
\end{tabular*}
\end{displaytable}

For the last two methods, Qwen returns a JSON object that pairs each gap
number with a string. Using the same base checkpoint for both lets us
change the request without changing Qwen's weights.

Our main comparison pairs Qwen2.5-Coder 7B with the diffusion model trained
from it. We checked the published tokenizer files for
\href{https://huggingface.co/Qwen/Qwen2.5-Coder-7B/tree/0396a76181e127dfc13e5c5ec48a8cee09938b02}{Qwen}
and \href{https://huggingface.co/Dream-org/Dream-Coder-v0-Base-7B/tree/2346ccd3be517d0d314152b988a3b9bafa7d6d63}{Dream-Coder}.
The base vocabulary and byte-pair merge rules match. Dream-Coder adds
special tokens for masking and the start of text. The models share a
starting point, but further training and decoding also differ. We cannot
attribute a score difference to bidirectional attention alone.

\subhead{Tasks and data}
We grouped Python programs from MBPP~\cite{mbpp} and HumanEval~\cite{humaneval}
into bundles. For prose we took the opening paragraphs of English Wikipedia
articles and recorded each article's revision. The development set used 271
bundles and 106 articles. We used different programs and articles for the held-out set, which had
72 bundles and 71 articles. The table counts tasks.
One bundle or article can supply several tasks, so we account for the shared
source when estimating uncertainty (Appendix~\ref{diagnostics}).

\begin{displaytable}
\begin{tabular*}{\linewidth}{@{\extracolsep{\fill}}lrrl@{}}
\toprule
Task & Dev & Held out & What must hold \\
\midrule
Identifier & 586 & 482 & Same legal Python name everywhere, tests pass \\
Signature and calls & 89 & 4 & Compatible parameter and argument lists, tests pass \\
Prose agreement & 325 & 269 & Identical strings matching the name pattern \\
Synthetic rename & 132 & 102 & Replace each marked mention, preserve other text \\
\midrule
Total & 1,132 & 857 & \\
\bottomrule
\end{tabular*}
\end{displaytable}

\lead{Repeated names}In Python we remove a name where the program defines it
and wherever the program uses it. Any legal name can pass if it is consistent
and the tests pass. When building the dataset, we check the original solution
for every task. For Python names we also check that the tests accept a new name.
In prose we remove repeated strings that look like names based on their
capitalization. We check that the answers agree and follow the same spelling
pattern. We strip whitespace around each fill before checking it. A passage
about one person can pass with someone else's name.
Writing \texttt{SpanName} in every gap without reading the text passed all
1,662 cases across both splits when we ignored token limits. The scores tell us
whether a model can repeat a usable name, but give little evidence that it
understands the program or knows whom a passage describes.

\lead{Signatures and calls}Here we remove a function's parameter list and the
arguments at its calls. For example, a definition might need \texttt{x, y}
where a call needs \texttt{3, 4}. The verifier checks that the arguments fit
the parameters, including their number and any keyword names, then runs the
program's tests. These 93 cases (4.7\% of 1,989) are the only ones designed
to test whether different fills work together.

\lead{Renames}We ask the editor to replace each marked occurrence of a string
in an article with \emph{Solace} in development or \emph{Meridian} in the
held-out set. Some targets are months or common nouns. A script can solve
every case by inserting the supplied name at the marked locations.

\subhead{Mask lengths and distances}
A \emph{slot} is one masked token position in Dream-Coder's input. If a name
appears at $k$ sites, we either give each gap three slots (F-S in the tables)
or divide eight slots equally among the gaps (F-T). In the second case,
eight gaps receive one slot each. Neither rule uses the length of the
original identifier. Qwen gets the same lengths as suggestions and can
write more or fewer tokens. For signatures and calls we allow extra
space to fit argument lists.
We measure the distance from the start of the first gap to the end of the
last in characters. The tables group distances into near (up to 40), mid (41--200)
and far (over 200). Programs and distances differ across gap counts.

\lead{Planned comparisons}Before testing on held-out data we chose the main methods,
the strongest development fill-in-the-middle (FIM) variant, the largest available
gap count at three slots and the comparison of target masks with patches.
We did not name a single primary test.

The held-out identifier tasks have at
most four gaps. All eight-gap results come from development. We added separate
JSON requests and remasking later. The copying tests, paired length comparisons,
verifier checks, exact scoring and repair analyses followed inspection of the results.

\section{Mask length in Dream-Coder}
\label{canvas}
We compared two mask lengths on the same Python programs. We required the
gaps and tests to match exactly, leaving 128 development pairs and 241
held-out pairs. Both runs used Dream-Coder-v0-Base-7B, 64 forward passes
and a temperature of 0.2. Changing mask length also changed the input size.
Different gap counts generally \mbox{used different programs}.

\begin{figure}[!htbp]
\centering\includegraphics[width=0.945\linewidth]{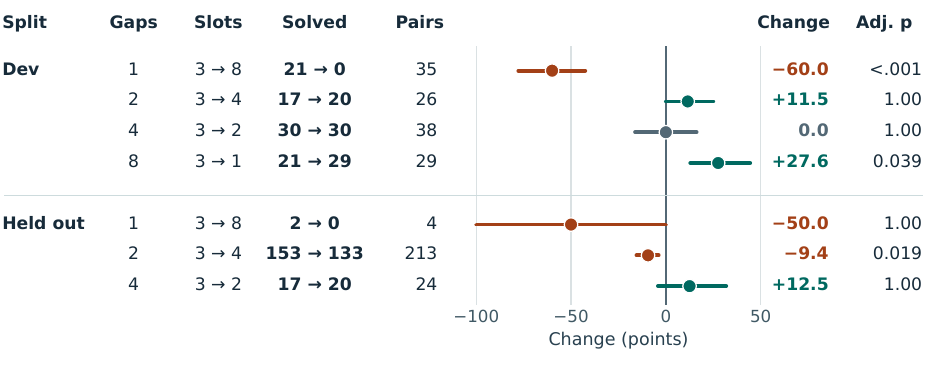}
\caption{The arrows show the two lengths and how many programs Dream-Coder solved
at each length. Dots give the change in success rate in percentage points.
Lines show 95\% intervals from resampling sources. We applied Holm's correction
to the seven two-sided sign tests (Appendix~\ref{diagnostics}).}
\label{figcanvas}
\end{figure}

\subhead{One missing name}
The largest change came on programs where the model had to fill just one gap.
With three slots Dream-Coder solved 21 of 35 development programs. With eight
slots it solved none. All 35 answers were invalid Python names. Some included
pieces of an assignment or a loop. The success rate fell by 60 percentage
points (95\% interval $[-77.8,-42.5]$, adjusted $p<0.001$).
Table~\ref{perf} includes all 35 failures in Dream-Coder's overall development
score of 508 out of 1,000. None of them involved keeping two names consistent.\looseness=-1

\subhead{One name missing in eight places}
On the 29 eight-gap programs, Dream-Coder solved 21 with three slots per gap
and all 29 with one. Five of the eight failures resembled the \texttt{2D\_list}
example. The model chose an invalid name and used it consistently. In two
more programs the names disagreed and at least one was invalid. Only one
program failed because the model chose different but legal names.
The eight extra successes came from eight sources. The gain was 27.6 points
(95\% interval $[12.9,44.4]$, adjusted $p=0.039$). Each program gave the same
pass or fail result at each length in three low-temperature runs. These repeats
add no new programs. Since the one-slot run solved every case, resampling these
cases can never give the three-slot run a higher score.

\subhead{Two and four gaps}
With two gaps, going from three to four slots helped on three of 26 development
programs and hurt on none. On the 213 held-out programs it helped on 12 and hurt
on 32 ($-9.4$ points, 70 sources, adjusted $p=0.019$). At four gaps both lengths
solved 30 development programs, but each \mbox{solved five that the other missed.}

\section{Asking Qwen for all the names at once}
\label{protocol}
On the 29 eight-gap programs, Dream-Coder solved 21 with three slots per gap.
Base Qwen2.5-Coder-7B solved one with FIM. Leaving later gaps blank often
gave Qwen invalid Python after the first gap (Appendix~\ref{cells}).
We tried two ways to show Qwen all the gaps. Both used the same base model,
program, numbered gaps, suggested lengths and constraints. A joint request
allowed 384 tokens for one JSON object with all the names. Separate requests
allowed 128 tokens per name. We inserted each answer before requesting the
next. Both used greedy decoding without feedback. The instructions, number of
calls, later inputs and total token allowance differed.

\begin{figure}[!htbp]
\centering\includegraphics[width=0.945\linewidth]{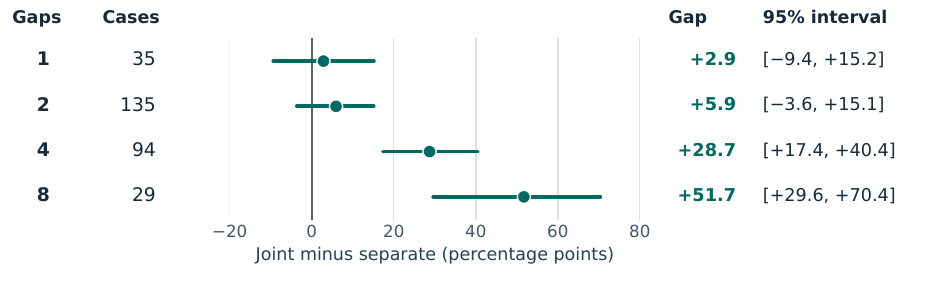}
\caption{Base Qwen with joint and separate requests. Both prompts suggested
three tokens per gap. Each row compares the same programs, with intervals
from resampling sources. Programs differ across rows.}
\label{figprotocol}
\end{figure}

With a joint request Qwen solved 21 of 29, the same number as Dream-Coder.
Each model solved seven programs the other missed. With separate requests
Qwen solved six. Sixteen programs passed only with a joint request and one
only with separate requests (two-sided exact McNemar $p<0.001$).

The 29 programs came from 27 sources. We repeated the comparison by source and
adjusted for the four gap counts (Appendix~\ref{diagnostics}). Joint requests
did better at eight gaps ($p=0.0015$) and four ($p<0.001$).

At one and two
gaps the adjusted values were 1.00 and 0.56. With Qwen Instruct at eight gaps,
joint requests solved 18 programs and separate requests solved five.

\begin{samepage}
\subhead{Copying the first answer}
We copied Qwen's first answer from the separate requests to every gap.
This guarantees agreement. We ran the original tests without calling
Qwen again. The prompt suggested three tokens per name. We did not test
removing the hint.

\begin{displaytable}
\begin{tabular*}{.97\linewidth}{@{\extracolsep{\fill}}llrrrrr@{}}
\toprule
Qwen checkpoint & Gaps & Cases & Valid first & Separate & Joint & Copy first \\
\midrule
Base & 2 & 135 & 113 & 86 & 94 & 103\\
 & 4 & 94 & 83 & 34 & 61 & 71\\
 & 8 & 29 & 29 & 6 & 21 & 25\\
\addlinespace
Instruct & 2 & 135 & 122 & 95 & 110 & 117\\
 & 4 & 94 & 89 & 41 & 59 & 86\\
 & 8 & 29 & 29 & 5 & 18 & 27\\
\bottomrule
\end{tabular*}
\end{displaytable}
\note{Development programs with three slots per gap. A valid first answer is a
legal Python name. The last three columns count programs that passed all checks.}
\end{samepage}

At eight gaps, base Qwen proposed a legal name first in all 29 cases,
but four programs failed after copying. Copying fixed 19 of 23 failures from
separate requests. It solved all 21 programs that passed with a joint
request and four more. The difference was inconclusive (two-sided
exact McNemar $p=0.125$).
\section{Repairing a wrong answer}
\label{cost}
\lead{Reusing names}A model that suggests different names may have a usable
answer among them. We checked the original answer first. If it failed, we
tried each distinct name in order, copying it to every gap. We stopped when
the program passed, we ran out of names or we had checked four answers in all.
Neither model generated new text.
With three slots per gap, this rule took Dream-Coder from 21 to 23 successes
and joint Qwen from 21 to 24. Separate requests gave the largest improvement,
from 6 to 26 of 29. With one slot, Dream-Coder solved all 29 immediately.
After repair, joint Qwen solved 24 and separate requests solved 26.
The tests comparing joint Qwen with Dream-Coder were inconclusive at both
lengths (adjusted $p=1.00$ and $0.125$, Appendix~\ref{budget}).

\begin{table}[!htbp]
\centering
\caption{Infilling results across tasks, excluding renames. Each method ran on
the same cases within a split. Time includes verification. NFE counts model
forward passes. We report mean time, passes and estimated token positions per
case. A dash means we could not recover the count for individual rounds.}
\label{perf}
\small
\begin{tabular*}{\linewidth}{@{\extracolsep{\fill}}lrrrrr@{}}
\toprule
System & Solved & Success, 95\% interval (\%) & Seconds & NFE & Positions\\
\midrule
\multicolumn{6}{@{}l}{\emph{Development, 1,000 instances from 376 sources}}\\
Dream-Coder &508&50.8 [46.8, 54.9]&1.17&64.0&17,412\\
Dream-Coder, remask &522&52.2 [48.2, 56.3]&2.61&157.0&---\\
FIM, base &407&40.7 [36.3, 45.3]&1.45&77.8&906\\
Separate JSON, base &422&42.2 [38.2, 46.2]&1.32&72.0&1,363\\
Joint JSON, base &658&65.8 [61.8, 69.8]&0.61&31.9&---\\
Joint JSON, instruct &668&66.8 [62.9, 70.5]&0.65&29.2&---\\
Repair, instruct &846&84.6 [81.6, 87.4]&1.25&52.7&938\\
\midrule
\multicolumn{6}{@{}l}{\emph{Held out, 755 instances from 143 sources}}\\
Dream-Coder &394&52.2 [46.5, 57.6]&1.20&64.0&16,431\\
Dream-Coder, remask &404&53.5 [47.7, 59.0]&2.57&154.3&---\\
FIM, base &376&49.8 [43.8, 55.6]&1.14&51.5&---\\
Joint JSON, instruct &524&69.4 [64.3, 74.4]&0.53&24.6&---\\
Repair, instruct &682&90.3 [87.3, 93.2]&1.08&38.9&788\\
\bottomrule
\end{tabular*}
\end{table}

\lead{Asking the models to try again}After a failure we masked the gaps that
the verifier flagged or whose answers differed from a strict majority. For
renames we looked for the old name in each edited passage. We kept the other
fills unless we could not locate the error, in which case we masked everything
again. Dream-Coder received no written feedback. It went from 508 to 522
successes in development and from 396 to 404 on held-out cases. The separate
single run in Table~\ref{perf} solved 394 held-out cases (Appendix~\ref{nested}).

Qwen Instruct received up to 800 characters of its previous answer and a
description of what failed, sometimes including the end of a Python traceback.
It could change any fill. It solved 178 more development cases and 158 more
held-out cases after revision. Both models had up to four attempts, but they
received different feedback and used different amounts of computation. The
same tests guided revision and determined the final score.

\lead{Time and computation}On one 80\,GB H100 with bfloat16 and a batch size
of one, Dream-Coder averaged 1.17 seconds per development case and Qwen Instruct
with repair averaged 1.25. On held-out cases Qwen was faster. Qwen can reuse
cached keys and values while Dream-Coder processes the full sequence repeatedly.
We estimated work by adding prompt and generated tokens for Qwen and multiplying
input length by forward passes for Dream-Coder. This estimate omits attention
cost, padding and verification.

\lead{Held-out programs}At four gaps with three slots each, FIM solved 10/24,
Dream-Coder 17/24, joint Qwen Instruct 16/24 and Qwen Instruct with repair 19/24.
Dream-Coder led FIM by 29.2 points (21 sources, 95\% interval $[0.0,56.5]$,
exact $p=0.118$). We did not run the two base Qwen JSON methods on this split.

\section{Checking a rename}
\label{edit}
We asked Qwen to replace \emph{Fame} with \emph{Solace} in a passage that
included \emph{Hall of Fame}. It returned \emph{Hall of Solace} for the word
\emph{Fame}. The editor inserted the answer exactly where we asked, producing
\emph{Hall of Hall of Solace}. Our original verifier accepted it.
The verifier counted whole words. It required the old name to disappear and
the new name to appear at least $k$ times for $k$ marked mentions. Deleting
one mention and duplicating another could pass. The unintended change rate
(UCR) measured edits to surrounding text, but we allowed its maximum value
of 1.0.\looseness=-1

We rescored the saved answers against the exact document we wanted. Given
$u_0 x_1 u_1\cdots x_k u_k$, we replaced each marked $x_i$ with the new name
$y$ at its original character offsets. The answer had to match
$u_0 y u_1\cdots y u_k$. For patches, every fill also had to equal $y$.
For full rewrites, we stripped outer line feeds from the reference to match
Qwen's parser (Appendix~\ref{ledger}). We allowed no extra attempts.

\begin{figure}[!htbp]
\centering\includegraphics[width=0.907\linewidth]{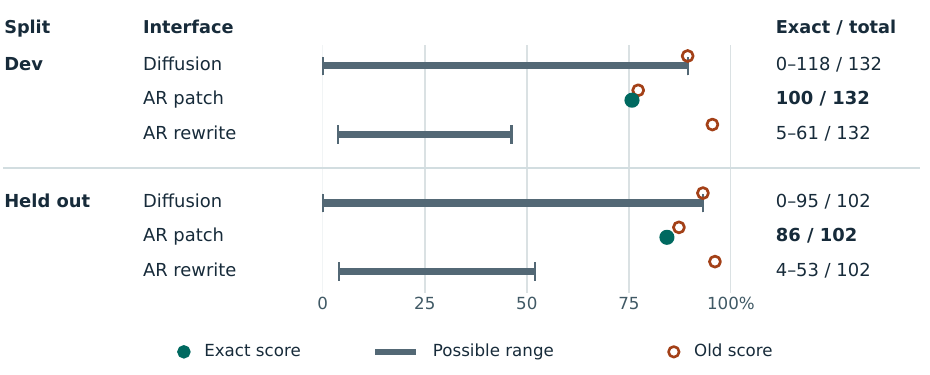}
\caption{Rename scores under the original rule (open circles) and exact scoring.
A bar spans the possible scores when part of the answer is missing. These ranges
reflect missing text. Both Qwen methods use the instruct model with repair.
Dream-Coder masks only the marked mentions.}
\label{bounds}
\end{figure}

\lead{Patches and full rewrites}The logs kept up to 800 characters per response.
We recovered every Qwen Instruct patch. Only ten final rewrites in development
and nine in the held-out set were complete. Five and four matched the reference,
respectively. We could rule out some partial rewrites because the part we
could read already differed from \mbox{the reference (Appendix~\ref{ledger})}.

The original rule favored rewrites over patches, 126 to 102 on development
and 98 to 89 on held-out cases. With exact scoring, patches passed 100/132
(75.8\%) and 86/102 (84.3\%). Even granting every uncertain case, rewrites
could pass at most 61/132 and 53/102. Correcting just the five false positives
for patches \mbox{would have left the ranking unchanged.}

\lead{Dream-Coder}For Dream-Coder masks and Qwen patches, the editor could
change only marked mentions. This preserved all other text by construction. Dream-Coder also received the length of the new name
(Appendix~\ref{settings}). Its logs ended before the generated text, so we
cannot check the replacements.
Under the original rule, Dream-Coder led patches by 12.1 points in development
(118 versus 102) and 5.9 points on held-out cases (95 versus 89). Twelve
held-out cases passed only with Dream-Coder and six only with patches
(exact $p=0.238$, 95\% source interval $[-1.0,13.3]$). Nine errors among
Dream-Coder's 95 passes would put it level with the 86 exact patches. Ten
would put it behind. The logs leave both possibilities open.

\section{Names in prose and arguments in code}
\label{transfer}
In the development set, 91 Wikipedia passages had at least three gaps with
three slots each. Dream-Coder solved 31. Qwen solved none with FIM, 36 with
separate requests and 70 with a joint request. Nine FIM answers left a gap
empty and the other 82 broke the capitalization or spelling rules. Since
these are code models working on prose, the FIM failures alone tell us little
about whether Qwen could keep names consistent.

A function's parameters and the arguments passed to it usually need different
fills. On this task, plain FIM solved 46 of 89 development cases and Dream-Coder
solved 42. FIM led in both two-gap groups, 24 to 20 of 42 and 21 to 15 of 39.
At four gaps Dream-Coder solved seven cases and FIM solved one. Those eight \mbox{cases came from just seven sources.}

\begin{table}[!htbp]
\centering
\caption{Function signatures and calls in the development set. Counts show
programs solved. Separate and joint requests used JSON without feedback.
Repair gave Qwen Instruct up to four attempts.}\label{struct}
\small
\begin{tabular*}{.99\linewidth}{@{\extracolsep{\fill}}llrr rr rr rr@{}}
\toprule
&&&&\multicolumn{2}{c}{Qwen base}&\multicolumn{2}{c}{Qwen instruct}&&\\
\cmidrule(lr){5-6}\cmidrule(lr){7-8}
View & $k$ & Cases & FIM & Separate & Joint & Separate & Joint & Repair & Dream-Coder\\
\midrule
F-S &2&42&24&4&7&21&21&26&20\\
F-T &2&39&21&3&6&19&22&26&15\\
F-S &4&8&1&0&0&0&2&2&7\\
\bottomrule
\end{tabular*}
\end{table}

Of the 89 cases, 22 passed only with FIM and 18 only with Dream-Coder.
The difference was 4.5 percentage points in favor of FIM, with a wide 95\%
interval across 46 sources $[-14.0,22.1]$. The held-out set contained just
four cases. The Qwen checkpoint also mattered. With a joint request, base
Qwen solved 13 on the first try. Qwen Instruct with its chat template solved
45 (Appendix~\ref{nested}).

\section{Discussion}
In the \texttt{resize} example, the developer has already supplied the new
name. Once the editor knows which uses of \texttt{width} refer to the
parameter, it can replace them directly. A script solved all 234 article
renames this way. SpanBench supplies the edit locations, so we did not test
whether a model could find them.

When the model needs to propose a name, the editor can ask once, insert
the answer at every linked site and run the tests. Copying guarantees
agreement, but even a legal name can break the program. Of 29 development
programs, 25 passed when we copied Qwen's first answer and 21 passed
when we asked for all eight names together. The methods differed on just
four programs. We cannot tell which would work better on new code.
Both prompts suggested three tokens per name. We used the published Qwen
tokenizer to count tokens in each first suggestion in isolation.
In 26 of 29 cases, the name took fewer than three tokens. We did not test
removing the hint. Copying only applies when the same text belongs at every site.

We divided eight masks across eight gaps regardless of the length of
the missing name. Dream-Coder solved all 29 programs. The tests accepted
any consistent name that worked, so this result tells us little about
predicting the length of a specific replacement. We would choose a mask
rule on development examples, then compare it with a joint request and
copying on new programs.

Trying the other names from Qwen's separate requests fixed one of the four
failures. We allowed four checks per program. At three slots per gap,
separate requests used 56 checks, joint requests 35 and Dream-Coder 34.
Repeating an invalid name left no alternative to try.

\lead{Limitations}Our main results cover Qwen2.5-Coder 7B and the diffusion model
trained from it. We also tested DreamOn on a smaller subset. Public programs may have appeared in
training. Most eight-gap cases spanned over 200 characters. We did not test
larger models, higher temperatures or diffusion with one gap at a time.
Our shared repair rule reused saved answers. To compare how well the models
revise, we would give both the same feedback, let them change the same
sites and score them on fresh tests. Isolating the effect of bidirectional
attention would also require controlling how the models were trained.
\appendix
\renewcommand{\arraystretch}{1.15}
\setlength{\intextsep}{7pt plus 1pt minus 1pt}

\section{Infilling results by task, distance and failure type}
\label{cells}
\begin{table}[!htbp]
\centering
\caption{Development cases solved out of $n$. S and J mean separate and joint
JSON requests to Qwen. Repair uses Qwen Instruct. D is one Dream-Coder run.
F-S gives each gap three slots. F-T divides eight slots among all the gaps.
Table~\ref{struct} covers function signatures and calls.}
\small
\begin{tabular*}{\linewidth}{@{\extracolsep{\fill}}llrr r rr rr rr@{}}
\toprule
&&&&&\multicolumn{2}{c}{Base}&\multicolumn{2}{c}{Instruct}&&\\
\cmidrule(lr){6-7}\cmidrule(lr){8-9}
Task & View & $k$ & $n$ & FIM & S & J & S & J & Repair & D\\
\midrule
Identifier & F-S &1&35&26&22&23&26&23&30&21\\
 & &2&135&98&86&94&95&110&129&89\\
 & &4&94&48&34&61&41&59&86&64\\
 & &8&29&1&6&21&5&18&23&21\\
 & F-T &1&35&26&23&23&24&22&30&0\\
 & &2&135&92&84&93&104&107&125&86\\
 & &4&94&46&38&63&43&56&80&77\\
 & &8&29&2&6&22&5&20&25&29\\
\midrule
Prose & F-S &2&106&11&32&75&31&66&86&27\\
 & &3&49&0&15&38&11&30&43&13\\
 & &4&22&0&12&18&7&15&16&10\\
 & &5&15&0&7&11&0&9&15&7\\
 & &6--7&5&0&2&3&2&3&3&1\\
 & F-T &2&106&11&36&82&31&71&85&11\\
 & &4&22&0&12&18&8&14&16&10\\
\bottomrule
\end{tabular*}
\end{table}
\begin{table}[!htbp]
\centering
\caption{Python names with three slots per gap. Each development entry gives
base Qwen's separate and joint successes, then the number of cases. Held-out
counts combine distances and list FIM, joint Qwen Instruct, Qwen Instruct with
repair and Dream-Coder, in that order. A dash means there were no cases.}
\small
\begin{tabular*}{.98\linewidth}{@{\extracolsep{\fill}}rccccr@{}}
\toprule
$k$ & Near & Mid & Far & Held-out successes & Held-out $n$\\
\midrule
1 &22 / 23 / 35&---&---&4 / 3 / 3 / 2&4\\
2 &26 / 31 / 45&28 / 33 / 45&32 / 30 / 45&149 / 148 / 197 / 153&213\\
4 &4 / 3 / 4&18 / 31 / 45&12 / 27 / 45&10 / 16 / 19 / 17&24\\
8 &---&0 / 3 / 5&6 / 18 / 24&---&0\\
\bottomrule
\end{tabular*}
\end{table}
\lead{Distance}Of 29 eight-gap programs, 24 spanned more than 200 characters
and five fell in the middle group. At long distances joint requests solved
18 eight-gap cases and separate requests solved six. At two gaps the order
reversed (30 versus 32). Of 24 held-out four-gap programs, 23 were in the
middle group.
We matched 35, 26, 38 and 29 development programs across lengths at one,
two, four and eight gaps. Among the 26 two-gap pairs,
Dream-Coder solved 17 with three slots per gap and 20 with four.

\lead{Why answers failed}At eight gaps all 232 separate calls to base Qwen
returned readable JSON. Of 23 failed programs, 21 contained an invalid name,
one used legal names that disagreed and one had a syntax error. In~total,~22 had names that disagreed. For FIM, 18 of the 28 failures had an empty fill.
The other ten had both invalid and inconsistent names. We counted each program
once, checking first for empty fills, then invalid names, disagreement, syntax
errors and failed tests.

\lead{Later gaps in FIM}Blanks worked better than markers (407 versus 368
of 1,000). At three slots per gap the counts were 98 versus 93 at two gaps,
48 versus 32 at four and one versus zero at eight. After we inserted
\texttt{SpanName} in the first of eight gaps, 13/29 programs compiled with
blanks, none with markers and all 29 with distinct legal placeholders.
We did not test model accuracy with placeholders.

\section{Rename audit and missing outputs}
\label{ledger}
We reviewed every recorded rename attempt, including the early runs used to
choose a baseline, edits with wider masks, repeats and follow-up experiments.

Of 3,050 attempts, we recovered a document or patch from 657. Another 58
complete responses failed to parse. The remaining 2,335 ended too early for
us to recover the answer. Of the 2,186 final attempts, the corresponding
counts were 334, 14 and 1,838.

For every recovered document we ran the original verifier and got the recorded
decision. Under exact scoring, each patch must supply the requested string
at every marked site, with no added spaces or punctuation. A missing entry
leaves the old name in place and fails.

\begin{table}[!htbp]
\centering
\caption{Final rename attempts. We exclude cases the model declined to run.
Old counts passes under the original rule. Read counts answers we could parse.
Bounds give the lowest and highest possible numbers of exact matches.
UCR is the mean unintended change rate among original passes, including partial
logs. A dash means we recovered no answer.}
\small
\begin{tabular*}{\linewidth}{@{\extracolsep{\fill}}lrrrrrr@{}}
\toprule
System & $n$ & Old & Read & Exact among read & Bounds & UCR\\
\midrule
\multicolumn{7}{@{}l}{\emph{Development}}\\
Qwen patch, base &132&59&58&58&58--59&0\\
Qwen patch, chat &132&102&132&100&100&0\\
Qwen rewrite, base &132&108&10&0&0&.04369\\
Qwen rewrite, raw instruct &132&110&13&0&0&.01353\\
Qwen rewrite, chat &132&126&10&5&5--61&.00722\\
Dream-Coder, targets &132&118&0&---&0--118&0\\
Dream-Coder, $\pm1$ &132&90&0&---&0--58&.00459\\
Dream-Coder, $\pm1$, repeat 2 &132&90&0&---&0--58&.00459\\
Dream-Coder, $\pm1$, repeat 3 &132&90&0&---&0--57&.00464\\
Dream-Coder, $\pm1$, revise &132&90&0&---&0--58&.00459\\
Dream-Coder, $\pm3$ &132&100&0&---&0--45&.01176\\
Dream-Coder, full &132&115&0&---&0--49&.01230\\
DreamOn, $\pm1$ &92&42&0&---&0--15&.01706\\
\midrule
\multicolumn{7}{@{}l}{\emph{Held out}}\\
Qwen patch, chat &102&89&102&86&86&.00005\\
Qwen rewrite, chat &102&98&9&4&4--53&.00609\\
Dream-Coder, targets &102&95&0&---&0--95&0\\
Dream-Coder, $\pm1$ &102&73&0&---&0--55&.00364\\
Dream-Coder, $\pm1$, revise &102&73&0&---&0--55&.00364\\
\bottomrule
\end{tabular*}
\end{table}

\lead{Calculating the bounds}The lower bound counts confirmed matches.
For the upper bound we also count incomplete answers that might still match.
An exact answer would have passed the original check and left the surrounding
text unchanged. We therefore exclude any failure or positive UCR. For a
rewrite we also compare the start of the saved text with the reference after
stripping outer line feeds. We skip this step if the response may include
a Markdown code fence. None of the Dream-Coder logs reaches the generated text.

Of the 117 incomplete Qwen Instruct rewrites that passed the original check
in development, 61 had zero UCR. Five of these already differed from the
reference. Adding the remaining 56 to the five confirmed matches gives an
upper bound of 61. On held-out cases the same calculation gives $4+49=53$.
Without comparing the start of each response the upper bounds would be 66
and 58.

\lead{Newlines in full rewrites}Every development article ends with a line feed.
Qwen's parser strips it from full rewrites. If we kept it in the reference,
every complete development rewrite would fail, including the five that
otherwise match exactly. Held-out articles have no final line feed.
We leave the reference unchanged for patches and diffusion and preserve all
internal whitespace, punctuation and capitalization.

\section{Scoring checks and statistical methods}
\label{diagnostics}
\lead{Unintended changes}We aligned words and punctuation with Python's
\texttt{SequenceMatcher}, disabling its automatic junk heuristic. We counted
each protected token the editor deleted or replaced. We also counted insertions
between protected tokens and at protected document edges. We ignored insertions
at the boundary of a marked span. We divided this sum by the number of protected
tokens in the original, capped the result at one and set it to zero if there
were no protected tokens. All 234 reference answers passed the original check
with zero UCR.
The alignment can miss changes in whitespace or match a repeated word to the
wrong occurrence.

In the Meteora article, a long answer inside a marked span
gave a UCR of $1/232$ even though the surrounding characters were unchanged.
We checked those characters directly for every patch we could recover,
adjusting offsets for the lengths of the replacements. All were intact.

\lead{Patch errors}Under the original rule, 30 Qwen Instruct patches failed
in development. In 22 final answers the new name was missing altogether.
The other eight put it in only some of the right places. In 20 cases the model
never used the requested name on any attempt. Two more patches passed the
original rule but added text at both sites, bringing the exact failure count
to 32. On the held-out set, four omitted the new name, nine replaced only
some mentions correctly and three more passed the old rule with wrong fills.
The five new failures came from articles on Radia Perlman and Machu Picchu in
development and Meteora, the Very Large Array and Luxor in the held-out set.
Among full rewrites that passed with a positive UCR, we had 60 development
cases and 40 held-out cases. Only four per split were complete. All eight
failed exact scoring. We could not check the missing text in the other rewrites
or in Dream-Coder's answers.

\begin{table}[!htbp]
\centering
\caption{Answers we constructed to test the verifier. Counts give accepted
answers out of all those tested. A duplicate parameter repeats a name in the
same function definition. These tests do not measure how often models make
the errors.}
\small
\begin{tabular*}{.99\linewidth}{@{\extracolsep{\fill}}llrr@{}}
\toprule
Input perturbation & Check & Development & Held out\\
\midrule
One empty gap & Infilling &0/1,000&0/755\\
One disagreeing value, $k>1$ & Equality &0/841&0/743\\
Duplicate parameter & Python &0/185&0/60\\
Exact splice & Exact rename &132/132&102/102\\
Omit one, double another & Old rename &132/132&102/102\\
Omit one, double another & Exact rename &0/132&0/102\\
Prepend ``Hall of'' to first fill & Old rename &132/132&102/102\\
Prepend ``Hall of'' to first fill & Exact rename &0/132&0/102\\
\bottomrule
\end{tabular*}
\end{table}

\lead{Missing answers}Under the original rule, 25 development cases passed
only with Dream-Coder's target masks and nine only with patches (exact
$p=0.009$, 95\% source interval $[4.2,20.3]$ points). If every Dream-Coder
pass were exact, it would lead the corrected patches by 18 cases in development
and nine on the held-out set. The actual held-out difference could be anywhere
from $-86$ to $+9$ cases. The interval for the original \mbox{rule cannot narrow that range.}

\lead{Statistical methods}We drew 20,000 bootstrap samples of sources with
replacement (sorted source tags, NumPy default generator, seed 20260826).
We kept every case from each sampled source and calculated percentile intervals
for success rates and paired differences across cases. Exact McNemar tests use
a two-sided binomial test on cases where the methods disagree. For the sign
test, we summed the paired differences for each source, assigned each sum
either sign with equal probability and counted both tails. We applied Holm's
correction separately to seven length tests, four base Qwen JSON tests and
two repair tests. \mbox{All other tests are unadjusted.}
\section{Model settings and original scores}
\label{settings}
\lead{Qwen}For fill-in-the-middle we used Qwen2.5-Coder-7B with its prefix,
suffix and middle markers, greedy decoding and a limit of 64 new tokens per
gap. The JSON prompts showed the text with numbered gaps, the suggested
lengths and any rules about matching names, legal identifiers and capitalization.
For signatures and calls we used the generic prompt. It omitted the rules
for matching arguments to parameters, though the verifier still checked them.
The joint prompt requested one JSON object with an entry for each gap. The
separate prompt said \emph{Now fill ONLY hole} followed by the gap number
and showed an example with one entry. If the requested key was missing,
we used the first value. If parsing failed, we inserted an empty string.

Unless marked raw, runs with Qwen Instruct used the tokenizer's chat template.
After a failure we gave the reasons and requested a correction in the same
format. Python tests ran in a separate process with a ten-second limit.
Feedback could include the last 1,200 characters of standard error.

\lead{Dream-Coder}We used the model's entropy sampler at temperature 0.2,
top-$p=0.95$ and algorithm temperature zero. For $m$ mask tokens we used
$\max(64,m)$ steps. We removed one trailing padding position added during
generation. For infilling, the model saw only the masked text.
For renames, Dream-Coder saw the instructions and the original article above
a masked copy. We tokenized the expected replacement to decide how many masks
to use, so the model knew the correct length. With only the target sites
masked, each replacement took two tokens. For wider edits we merged overlapping
groups of sentences. We inserted the generated text at the original offsets.
Qwen's patch prompt gave both names and showed numbered gaps in place of
the mentions. For rewrites Qwen saw the entire original article.

\begin{table}[!htbp]
\centering
\caption{Original results including renames scored by counting names. We used
1,132 development cases and 857 held-out cases. The default Dream-Coder run
could edit one sentence on either side of each target sentence.}
\small
\begin{tabular*}{\linewidth}{@{\extracolsep{\fill}}lrrrrr@{}}
\toprule
System & Dev solved & Dev seconds & Dev NFE & Dev positions & Held solved\\
\midrule
Dream-Coder &598&1.55&74.7&27,074&467\\
Until success, up to three runs &607&2.83&140.6&49,255&---\\
Verifier remasking &612&3.19&171.8&---&477\\
Instruct proposal &789&1.06&59.2&---&621\\
Instruct repair &972&1.69&85.3&925&780\\
\bottomrule
\end{tabular*}
\end{table}

\lead{Retries}Appendix F of the workshop manuscript reported 521 cases that
failed all four attempts. The correct count is 520. Of 534 initial failures
in the development run, 14 passed on a later attempt.
The independent Dream-Coder run and the first round of the revision run each
solved 598 cases but disagreed on 12. Compared with the independent run,
revision gained 15 successes and lost one. Both failed on 519 cases.

On the held-out set, revision raised the score from 469 to 477. The independent
run solved 467. Across three low-temperature development runs, 1,113 of
1,132 cases had the same outcome every time.

\lead{Totals with exact scoring}Adding the possible exact rename scores to
the infilling scores gives 851--907 successes for Qwen Instruct with repair
and 508--566 for Dream-Coder in a single run. On held-out cases the ranges
are 686--735 and 394--449. Qwen stays ahead throughout both ranges.

For development renames, masking just the targets took 1.83 seconds on average,
patches took 2.02 and rewrites took 5.01. The mean numbers of forward passes
were 64.0, 41.3 and 332.4.

\section{Repairing saved answers}
\label{budget}
We used the same rule for both models on tasks that required one name in
every gap. The editor saw only whether an answer passed. It could try names
from the first answer, but it could neither ask the model for another name
nor read the error messages. Appendix~\ref{nested} covers the separate runs
where the models tried again.

\subhead{Which answers we checked}
For Dream-Coder we used the independent single run. For Qwen we used the
first joint response or the complete set of separate responses. We counted
the original answer as one attempt and kept its recorded verdict. If it failed,
we read the fills in document order, trimmed whitespace and kept the first
occurrence of each nonempty name.
We tried each of these names in turn at every site and ran the original
verifier. We skipped any answer identical to the original. We stopped after
the first success, after the last available name or after four attempts,
whichever came first. An invalid identifier counted even if the program
never ran. If we could not parse the model's answer, the first attempt
still counted and there were no names to try.

Across both splits the logs preserved the fills for 799 failed Dream-Coder
answers. The other four reached the Python tests with all names already
equal, so copying could not help. We left out FIM because its logs did
not preserve every failed fill. We also excluded signatures, calls and
renames, which require a different rule.

\begin{table}[!htbp]
\centering
\caption{Programs solved out of 29 with a limit of $B$ answers per program.
The last column counts how many answers we actually checked across all programs
when the limit was four. All runs used base models.}
\small
\begin{tabular*}{.97\linewidth}{@{\extracolsep{\fill}}llrrrrr@{}}
\toprule
Slots per gap & First proposal & $B=1$ & $B=2$ & $B=3$ & $B=4$ & Checks used\\
\midrule
3 (F-S) & Qwen separate &6&25&26&26&56\\
 & Qwen joint &21&24&24&24&35\\
 & Dream-Coder &21&22&23&23&34\\
\midrule
1 (F-T) & Qwen separate &6&25&26&26&57\\
 & Qwen joint &22&24&24&24&34\\
 & Dream-Coder &29&29&29&29&29\\
\bottomrule
\end{tabular*}
\end{table}

\subhead{Results on eight-gap programs}
With three slots per gap, Qwen's separate requests provided enough names to
raise its score from 6 to 26. The editor checked 56 answers in total, compared
with 35 for joint Qwen and 34 for Dream-Coder. The limit was the same for all
three methods. How often the editor could try again depended on how many
different names the model supplied.

We compared joint Qwen with Dream-Coder on the same 29 programs. At three
slots both initially solved 21, with seven successes unique to each. After
repair, six passed only with Qwen and five only with Dream-Coder. The
difference was 3.4 percentage points in favor of Qwen (95\% source bootstrap
interval $[-18.5,24.2]$).

\begin{samepage}
At one slot, five passed only with Dream-Coder and none only with Qwen.
Those five cases came from five sources. Since Dream-Coder solved all 29,
resampling these programs cannot give Qwen a lead. Two-sided source sign
tests gave $p=1.00$ at three slots and $p=0.063$ at one, or $1.00$ and
$0.125$ after Holm's correction. Neither comparison settles which method
would do better on new programs.
\par\end{samepage}

After repair, Qwen went from one more success than Dream-Coder to five
fewer, a change of $-20.7$ percentage points. We changed the suggested
length in Qwen's prompt at the same time as the number of masks in
Dream-Coder's input. Either change could have affected the result.

\section{Scoring fewer sites and allowing more attempts}
\label{nested}
\subhead{Scoring the same eight answers at fewer sites}
We kept the original programs, prompts and answers. First we copied the
first name to all eight sites and ran the tests. We then required the last
name to match the first. For four sites, we kept both ends and averaged
over all 15 ways to choose two of the six sites between them. Finally, we
required all eight names to agree. Missing or extra keys always failed.
From two sites onward the distance between the first and last site was fixed.

\begin{displaytable}
\small
\begin{tabular*}{.97\linewidth}{@{\extracolsep{\fill}}llrrrr@{}}
\toprule
Slots per gap & Base proposal & First & Endpoints & Four sites & All eight\\
\midrule
3 & Qwen separate &25&12&9.07&6\\
  & Qwen joint &24&21&21.00&21\\
  & Dream-Coder &22&22&21.67&21\\
1 & Qwen separate &25&13&9.73&6\\
  & Qwen joint &24&22&22.00&22\\
  & Dream-Coder &29&29&29.00&29\\
\bottomrule
\end{tabular*}
\end{displaytable}
\note{Programs solved out of 29. The four-site column averages 15 scores
for the same programs.}

With three slots per gap, Qwen's first separate answer worked in 25 programs.
In 13 of those the last answer differed from the first. Requiring agreement
at every site ruled out another six. This tells us where the answers diverged.
It cannot tell us what Qwen would have written with fewer gaps in the prompt.

We prepared 116 prompts with one, two, four or eight gaps in the same 29
programs. Since fewer gaps leave some names visible, we supplied the target
name in every prompt. From two gaps onward we always masked sites 1 and 8.
The verifier accepted all 116 references and rejected all 116 answers with
one wrong name. We have yet to run either model on these copying tasks.

\subhead{New answers from the models}
We counted the cases each model solved within one, two, three or four attempts.
Every unsuccessful run recorded all four attempts. The first Dream-Coder
answer here comes from the remasking run and may differ from the independent
run in Appendix~\ref{budget}. The models received different \mbox{feedback (Section~\ref{cost}).}

\begin{displaytable}
\small
\begin{tabular*}{.99\linewidth}{@{\extracolsep{\fill}}lrrr@{}}
\toprule
Cases & Dream-Coder base & Qwen base & Qwen instruct\\
\midrule
Eight gaps, 3 slots (29) &21 / 21 / 21 / 21&21 / 23 / 23 / 23&18 / 22 / 23 / 23\\
Eight gaps, 1 slot (29) &29 / 29 / 29 / 29&22 / 23 / 23 / 24&20 / 22 / 25 / 25\\
Signatures and calls (89) &42 / 42 / 42 / 42&13 / 13 / 13 / 13&45 / 50 / 54 / 54\\
Development (1,000) &508 / 518 / 521 / 522&658 / 686 / 698 / 701&668 / 807 / 841 / 846\\
Held out (755) &396 / 401 / 403 / 404&---&524 / 663 / 681 / 682\\
\bottomrule
\end{tabular*}
\end{displaytable}
\note{Cumulative successes after one, two, three and four attempts. The first
three rows are development subsets. We excluded renames. We have no held-out
run for joint base Qwen.}

\lead{Results by task}With the copying rule in Appendix~\ref{budget},
joint base Qwen solved 433 of 586 development programs and Dream-Coder solved
416 ($+2.9$ points, 95\% interval $[-4.1,9.7]$). Most of Qwen's lead came
from prose. It solved 270 of 325 passages against Dream-Coder's 138, accounting
for 132 of its 149 extra successes across the two tasks. Copying does not
apply to signatures and calls.

A direct test of revision would let each model answer jointly and one gap
at a time. Both would receive the same error information and could revise the
same sites. We would measure time separately and keep the final tests \mbox{hidden until revision ended.}
\section{Data and code}
\label{data}
The benchmark and results are available at
\href{https://github.com/moonshot-s/spanbench}{\texttt{github.com/moonshot-s/spanbench}}.
To check the main counts without running the models, run
\texttt{python3 analysis/check\_tables.py} from the repository root
with Python 3.10 or later. The \texttt{results/} directory contains
case-level scores, paired comparisons, the rename audit and a guide to the
tables. It also lists the data sources, Wikipedia revision IDs and file
hashes. We provide the task builders, model interfaces and scoring code.
We exclude the original programs and passages, raw model responses and
model weights.

The table gives the first 16 characters of each dataset's SHA-256 hash.
\begin{displaytable}\small
\begin{tabular*}{.94\linewidth}{@{\extracolsep{\fill}}lrrr@{}}
\toprule
Split & Seed & Without answers & With answers\\
\midrule
Development & 20260823 & \texttt{3617deced7f3f47d} & \texttt{29adb9316e4d307e}\\
Held out & 20260826 & \texttt{e63cd6616e5d4e42} & \texttt{f6080c658643273d}\\
\bottomrule
\end{tabular*}
\end{displaytable}
\lead{Held-out runs}We allowed four FIM attempts by mistake. The first
and last answers had the same pass or fail result in every case. We report
only the first attempt's score, time and forward passes. We used Transformers
4.46.2 for diffusion and 5.15.1 for Qwen.

\lead{Coverage}FIM and separate JSON cannot return full documents.
DreamOn-v0-7B requires one continuous gap. It solved 17/70 single-gap code
cases and 42/92 renames under the original rule. It could not attempt 930
cases with multiple gaps or 40 edits with disjoint regions.

\lead{Choosing a baseline}We chose Qwen variants after inspecting development
errors. Under the original rule, repair solved 809/1,132 cases with base Qwen,
887 with Qwen Instruct and 972 with its chat template. Both post-training
and prompting changed before the held-out evaluation.

\end{document}